# Spectral-View Multiscale Fusion for Open-Set ECG Classification Using Only Known Classes

Dongchen Wu[#], Xidong Wu[#], Mingji Chen, Chaoqun Yu, Liping Xie[*]

College of Medicine and Biological Information Engineering, Northeastern University, Shenyang 110169, China

# Dongchen Wu and Xidong Wu contributed equally. * Corresponding author: Liping Xie.

## Abstract

An electrocardiogram (ECG) classifier may assign a familiar label to a pattern absent from its training set. We study how to reject such inputs using only known classes for training, model selection and threshold calibration. Our network partitions each lead into a retained Fourier reconstruction and its residual. Separate encoders capture the two signals, and an outer product models their feature interactions. We evaluate the network on four public ECG datasets and separate the effects of training from those of rejection. On a deduplicated CPSC2018 split with three classes held out, the full model achieved a macro-F1 of 68.61 ± 3.37% over three seeds, compared with 68.48 ± 4.03% for continued cross-entropy training. On identical checkpoints, OpenMax increased unknown recall from 24.86% to 33.69% over maximum softmax probability, while the false rejection rate for known records rose from 10.43% to 10.64%. On PTB-XL, with disjoint patient identifiers, macro-F1 averaged 60.77 ± 0.83% over ten seeds. The model detected only 17.20 ± 2.45% of held-out hypertrophy records. These results highlight the value of measuring unknown recall alongside aggregate F1 when evaluating open-set ECG classifiers.

## 1. Introduction

A classifier trained to recognize right bundle branch block may assign the same label to an unfamiliar left bundle branch block. In a closed set, the classifier must choose among the diagnoses it knows. When the available labels are incomplete, even an accurate classifier can therefore make a confident error. An open-set ECG classifier has a second task. It must decide when the evidence for every known class is too weak to justify a prediction.

Deep networks can distinguish predefined rhythms in ambulatory recordings and diagnostic labels in 12-lead ECGs (Hannun et al., 2019; Ribeiro et al., 2020). Those evaluations measure discrimination within a specified label set. They leave open a practical question for a new classifier trained on a limited set of annotations. How can its rejection threshold be set before examples of the missing classes are available?

Recent ECG studies address this question under different assumptions. Zhou et al. (2024) synthesized hard negatives from known ECGs using clinical knowledge and learned class-specific acceptance regions. Yu et al. (2025) combined activation clipping with energy scoring for unfamiliar beats and evaluated clipping thresholds on a mixture of known and held-out beats. Koh and Jang (2026) used an unlabeled pool containing out-of-distribution ECGs to filter pseudo-labels. These designs differ in what the model can learn about a possible unknown class before deployment.

We consider the case in which development data contain only examples assigned to known classes. Two decisions then become closely linked. A representation must retain small morphological differences as well as longer rhythm patterns. A rejection rule must use the variation within known classes to decide when a new recording is atypical. Improvements in classification alone can conceal failures at this second decision, particularly when unknown examples are rare.

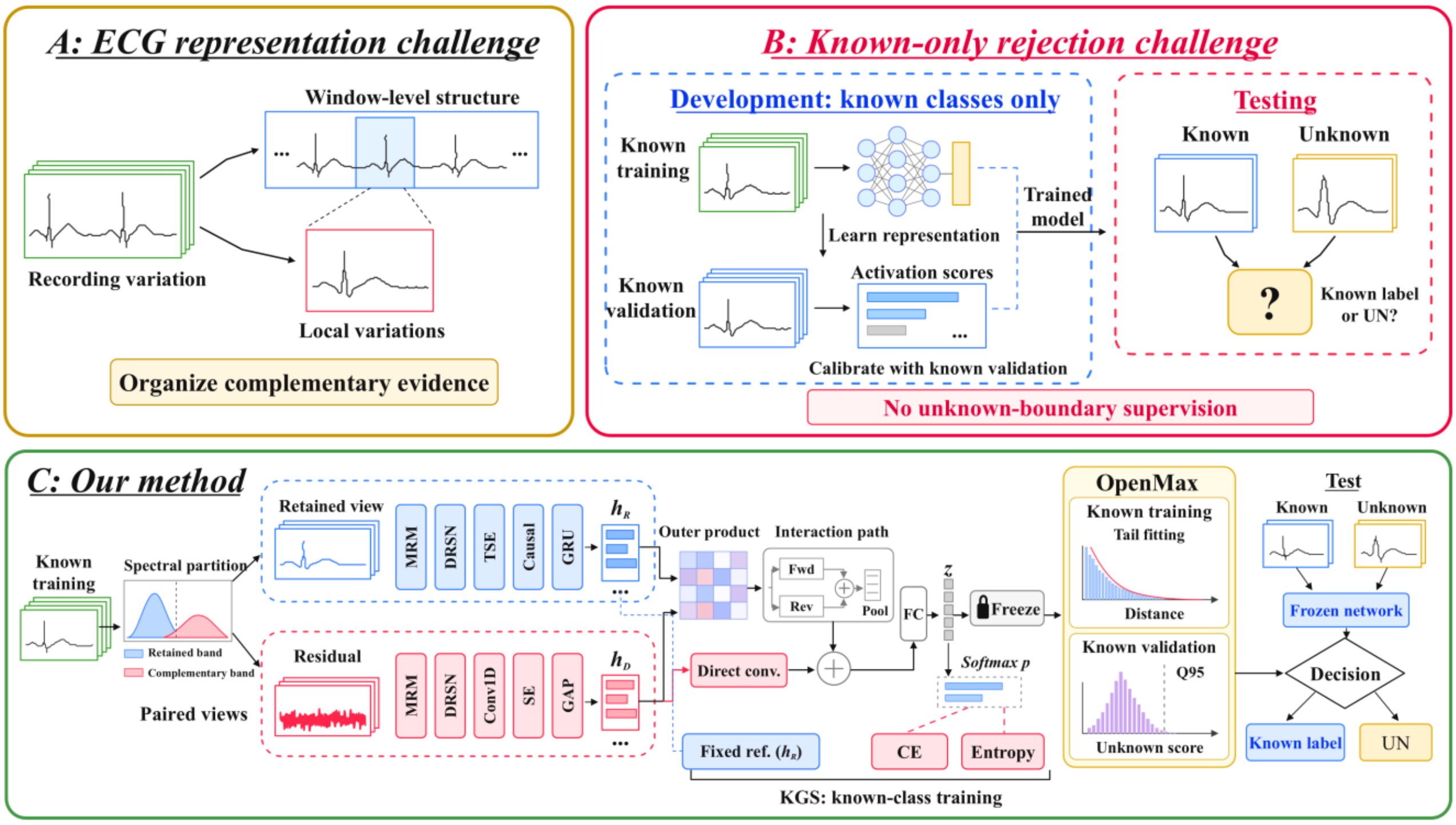

**Fig. 1.** The open-set ECG task. (A) A recording contains both local waveform changes and longer temporal structure. (B) Held-out classes appear only at evaluation. (C) Two signal views are encoded and fused before the frozen classifier is calibrated. Waveforms, spectra and class distributions are schematic. Equation (9) defines the binary mask.

Figure 1 outlines our approach. For each lead, we reconstruct a selected portion of the Fourier spectrum and subtract this reconstruction from the input. The residual preserves signal components that a low-pass reconstruction would discard. We train separate encoders for these views, then use the distribution of the resulting class activations to calibrate rejection. We make three contributions.

1. **Complementary ECG representations.** Our spectral-view network, identified as TVTIF-MSBFN in the code, combines a recurrent context encoder and a convolutional residual encoder. An outer product exposes pairwise interactions that a linear projection of concatenated features cannot express directly.

2. **Training and calibration with known classes.** We combine fixed feature references and a posterior entropy penalty with cross-entropy training. OpenMax fits class-specific activation tails after training, and correctly classified known validation samples determine the rejection threshold. We call the training objective known-class geometry shaping (KGS) and the combined method KGS-OpenMax.

3. **Separate tests of training and rejection.** We vary the signal inputs, fusion module and regularization terms under matched training budgets. We then compare rejection scores on identical checkpoints and report unknown recall alongside aggregate F1. A separate patient-disjoint evaluation tests transfer to unseen individuals.

# 2. Related work

## 2.1. Representing morphology and rhythm

Convolutions can detect local waveform features in single-lead and multilead ECGs (Cai et al., 2020; L.-R. Liu et al., 2024). Recurrent networks combine such features over longer intervals, using multiscale wavelet sequences for heartbeat classification (Yildirim, 2018) or convolutional features for atrial fibrillation detection (Petmezas et al., 2021). Xia et al. (2023) modeled relationships between heartbeats with a Transformer, while Jin et al. (2025) used beat and rhythm structure to pretrain representations for several downstream tasks.

Atienza et al. (2025) separated relatively stable patient attributes from time-varying physiological states. Ao et al. (2026) used a frequency pyramid and interactions between time and frequency representations to classify ECGs. These studies motivate complementary representations. Here the two branches receive time-domain signals whose sum reconstructs the input. A control with two identical half-amplitude inputs tests whether the specific partition contributes beyond providing a second encoder.

### 2.2. Learning a rejection rule

Open-set recognition extends a known-class decision rule to inputs outside its label space (Scheirer et al., 2013; Geng et al., 2021). One family of methods uses negative examples to delineate this space. Entropic Open-Set and Objectosphere losses penalize confident predictions on background data (Dhamija et al., 2018). G-OpenMax generates candidate unknowns (Ge et al., 2017), OpenGAN combines generated and open data (Kong and Ramanan, 2021), and Jiang et al. (2025) construct latent prototypes to represent potential unknown classes. Each design must specify which examples or features serve as negatives.

Other methods estimate the region occupied by known samples. Deep SVDD learns a compact region for a single class (Ruff et al., 2018). Class Anchor Clustering uses fixed references in logit space (Miller et al., 2021). Adaptive spherical and ellipsoidal boundaries accommodate differences in class spread and direction (Zhang et al., 2021; Zou et al., 2026). We place a fixed reference on an intermediate ECG feature and estimate rejection statistics separately in the final activation space.

OpenMax estimates the upper tail of within-class distances and transfers part of the activation of an atypical sample to an unknown class (Bendale and Boult, 2016). Variants model nonmatching activations, incorporate feature magnitude or revise tail estimation (Lyu et al., 2023; Cruz et al., 2024; Yin et al., 2025). Medical applications include unfamiliar echocardiographic views and tumor methylation profiles (Zamzmi et al., 2022; Lee et al., 2025). The tail fit depends on how many correctly classified training examples each class provides. We therefore compare OpenMax with alternative scores on the same learned representations.

### 2.3. What counts as an unknown ECG?

In ECG biometrics an unknown is an unenrolled person (Wu et al., 2023). Here it is an unrepresented label. A beat from a familiar patient can have an unseen morphology, and an ECG from a new patient can still have a known label. We distinguish class holdout from patient separation throughout the experiments.

Zhou et al. (2024) evaluated a knowledge-guided contrastive model on clinical diagnoses, including PTB-XL with hypertrophy held out. Yu et al. (2025) tested rejection at the beat level, where a local waveform change can determine the label. In the semi-supervised PTB-XL experiments of Koh and Jang (2026), both ST/T changes and hypertrophy were held out, and out-of-distribution examples constituted 30% or 60% of the unlabeled pool. Our PTB-XL experiment retains ST/T changes as a known class and reserves hypertrophy for testing. These differences in label space and information access limit comparisons of headline scores.

## 3. Methods

### 3.1. Problem formulation and model overview

This study considers open-set ECG classification defined over dataset-specific label spaces. Let the set of known ECG classes available during model development be

$$\mathcal{C}_K = \{1, \ldots, K\}, \tag{1}$$

where $K$ denotes the number of known classes. Let $\mathcal{C}_U$ be the set of ECG classes held out for final testing, satisfying

$$\mathcal{C}_K \cap \mathcal{C}_U = \emptyset. \tag{2}$$

The training set $D_{\mathrm{tr}}$ and validation set $D_{\mathrm{val}}$ contain only samples from $\mathcal{C}_K$, whereas samples from $\mathcal{C}_U$ are used exclusively for final open-set testing. During testing, the original classes in $\mathcal{C}_U$ are merged into a single unknown class $U$. Thus, for an input ECG signal $x$, the model's final open-set decision is

$$F(x) \in \mathcal{C}_K \cup \{U\}. \tag{3}$$

Figure 2 shows how the network transforms an input $x$. Its residual view $x_D$ and retained-spectrum view $x_R$ satisfy $x_R + x_D = x$. Independent encoders produce a pooled convolutional feature $h_D$ and a gated recurrent unit (GRU) feature $h_R$.

The outer product of $h_D$ and $h_R$ encodes interactions between the branches. A forward–reverse fusion module combines these interactions with a direct residual path to form $h_F$. Dropout and a linear layer yield $K$ logits,

$$z = f_\theta(\boldsymbol{x}) \in \mathbb{R}^K. \tag{4}$$

where $f_\theta(\cdot)$ denotes TVTIF-MSBFN with parameters $\theta$, and $z = [z_1, \ldots, z_K]$ contains the classification activations corresponding to the $K$ known classes. Applying softmax yields the posterior probability vector $p$ over the known classes.

In Fig. 2C, a fixed class reference constrains $h_R$. Cross-entropy and entropy regularization act on $p$. Only examples from $\mathcal{C}_K$ enter training and model selection. Section 4.4.3 gives the training schedules.

We freeze the network, fit a tail distribution to distances between training logits $z$ and their corresponding class means, and estimate a threshold $\tau$ from known validation examples. At inference, OpenMax uses this threshold to assign the rejection label $U$ or return a known class (Fig. 2D).

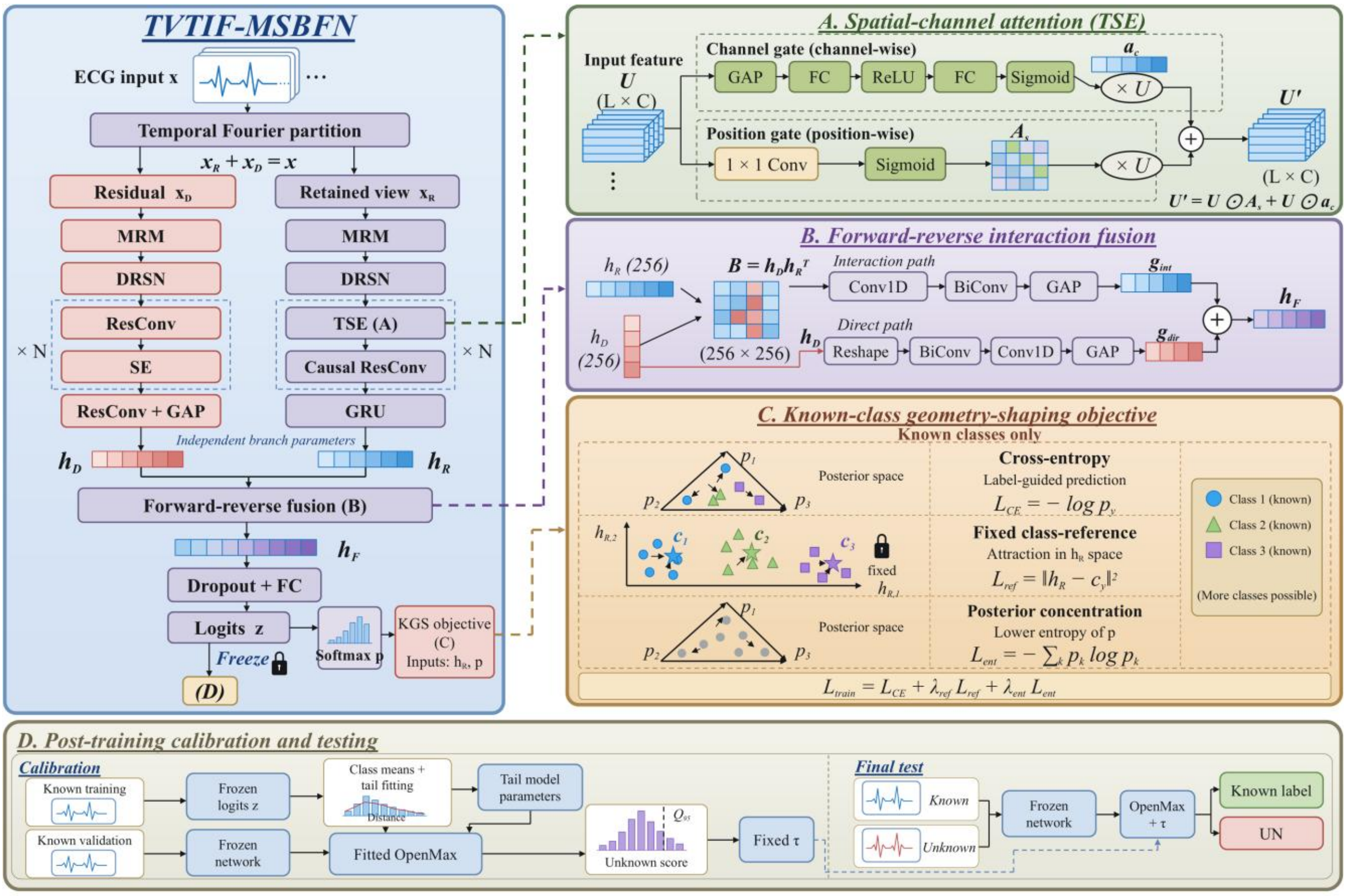

**Fig. 2.** TVTIF-MSBFN and KGS-OpenMax. (A) A position gate weights individual features, and a channel gate shares weights across positions. (B) Fusion operates along feature coordinates. (C) Equations (27)–(30) define the three training losses. (D) Known training examples determine the activation tails, and known validation examples set the rejection threshold.

## 3.2. Complementary spectral views

Before feature extraction, the ECG spectrum is partitioned along the temporal-frequency axis to construct a retained-spectrum reconstruction and a complementary residual. Both components are fed into the subsequent encoding branches as real-valued time-domain signals.

Let an ECG sample be

$$x \in \mathbb{R}^{C \times T}, \tag{5}$$

where $C$ is the number of input ECG leads and $T$ is the number of temporal samples in each lead. For the single-lead inputs from MIT-BIH, CinC2017, and CPSC2018, $C = 1$; for the 12-lead PTB-XL inputs, $C = 12$.

For the $c$th lead $x_c \in \mathbb{R}^T$, the real fast Fourier transform is applied along the temporal axis:

$$X_c[k] = \mathrm{rFFT}(x_c)[k], k = 0, \ldots, N_f - 1, \tag{6}$$

where $X_c[k]$ is the complex Fourier coefficient of lead $c$ at the $k$th nonnegative frequency bin, and $N_f$ is the total number of nonnegative-frequency coefficients produced by the real Fourier transform, defined as

$$N_f = \left\lfloor \frac{T}{2} \right\rfloor + 1. \tag{7}$$

For multilead ECGs, this transform is applied independently to each lead.

Given a spectral-retention ratio $\rho$, the cutoff index is defined as

$$k_c = \lfloor \rho \, N_f \rfloor, \tag{8}$$

where $\rho \in (0,1)$ controls the fraction of nonnegative-frequency coefficients retained. A binary spectral mask is constructed using $k_c$:

$$M_\rho[k] = \begin{cases} 1, k < k_c \\ 0, k \geq k_c. \end{cases} \tag{9}$$

Here, $M_\rho[k] = 1$ indicates that the corresponding Fourier coefficient is retained, whereas $M_\rho[k] = 0$ indicates that it is set to zero.

Applying the inverse real Fourier transform to the masked spectrum yields the retained-spectrum reconstruction for lead $c$:

$$x_{R,c} = \mathrm{irFFT}\left( M_\rho \odot X_c; n = T \right), \tag{10}$$

where $\odot$ denotes elementwise multiplication, and $\mathrm{irFFT}(\cdot; n = T)$ reconstructs a real-valued time-domain signal of length $T$ from the processed spectrum. The corresponding complementary residual is defined as

$$x_{D,c} = x_c - x_{R,c}. \tag{11}$$

Here, $x_{R,c}$ and $x_{D,c}$ denote the retained-spectrum reconstruction and complementary residual components of lead $c$, respectively.

Applying these operations to all leads yields the retained-spectrum view $x_R$ and the complementary residual view $x_D$. According to Eq. (11), the two views satisfy

$$x_R + x_D = x. \tag{12}$$

up to floating-point precision. This identity concerns the input signals. Whether the network can use the information in $x_R$ and $x_D$ depends on its encoders and fusion module.

In our experiments, $\rho = 0.8$. Thus, $x_R$ is reconstructed from approximately the first 80% of nonnegative temporal-frequency coefficients in index order, while $x_D$ represents the residual time-domain component corresponding to the remaining coefficients. Because $\rho$ is defined as a fraction of Fourier bins, the same value corresponds to different physical cutoff frequencies in datasets with different sampling rates.

For single-lead datasets, this process produces two single-channel time-domain views, $x_R$ and $x_D$. For PTB-XL, it produces two time-domain views, each containing 12 leads. The views are then fed into specialized encoding branches with independent parameters for feature extraction. Subsequent cross-view interaction and fusion produce representations for classification and open-set rejection.

## 3.3. The TVTIF-MSBFN network

After temporal spectral partitioning, the retained-spectrum view $x_R$ and the complementary residual view $x_D$ are fed into two encoding branches with independent parameters. Both views first pass through multiscale residual-shrinkage front ends with the same architecture, which organize local responses across scales in a consistent manner. Different encoding structures then extract the features of each view. For $x_R$, spatial–channel attention, dilated causal residual convolutions, and a GRU model contextual relationships within the observation window. For $x_D$, multiple residual convolutional stages and SE channel recalibration extract local convolutional features. The branches produce $h_R$ and $h_D$, respectively. The forward–reverse interaction fusion module in Fig. 2(B) then establishes relationships between the two representations and produces the final fused feature $h_F$.

### 3.3.1. Multiscale residual-shrinkage front end

Local ECG morphology spans different temporal ranges. Before the two specialized encoders, multiscale convolutions therefore organize local responses with different receptive fields. The two spectrally partitioned views also contain feature responses with substantial amplitude differences. Adaptive soft thresholding is consequently introduced after multiscale feature extraction to regulate low-amplitude activations on a per-channel basis. Both branches use a front end comprising a multiscale residual module and a residual-shrinkage unit. The front ends share the same architecture but have independent parameters.

Each front end begins with a one-dimensional convolution with 32 output channels, a kernel length of 12, and a stride of 2, followed by batch normalization and ReLU activation.

A multiscale residual module (MRM) with hierarchical cross-group connections is then applied (Gao et al., 2021). The convolutionally mapped features are divided evenly into four groups, $V_1, \ldots, V_4$, along the channel dimension. The first group is convolved independently, whereas each subsequent group adds the preceding group's output to its own input:

$$
\begin{gathered}
Y_1 = K_1(V_1), \\
Y_g = K_g\left(V_g + Y_{g-1}\right), \; g = 2,3,4.
\end{gathered}
\tag{13}
$$

Here, $K_g(\cdot)$ denotes the convolution operation in group $g$, and the four groups use kernel lengths of $1,3,5,7$, respectively. Each subsequent group thus receives previously encoded feature responses while increasing the convolutional scale.

The four outputs are concatenated along the channel dimension, integrated through a $1 \times 1$ convolution, and connected residually to the module input:

$$
S_M = S + \mathrm{Conv}_1(Y_1 \| Y_2 \| Y_3 \| Y_4). \tag{14}
$$

Here, $S$ and $S_M$ denote the input and output of the MRM, respectively, and $\|$ denotes concatenation along the channel dimension. Local features extracted at different convolutional scales are thereby organized jointly within the same front end.

The MRM is followed by a residual-shrinkage unit (Zhao et al., 2020). Let $R$ denote the residual response produced by two convolutional layers. Adaptive thresholds are first generated from the mean absolute response of each channel:

$$
\begin{gathered}
a = \mathrm{GAP}(|R|), \\
s = \sigma\left[W_2 \delta\left(\mathrm{BN}(W_1 a)\right)\right], \; \tau = a \odot s.
\end{gathered}
\tag{15}
$$

Here, $a$ is the mean absolute channel amplitude, $s$ is the scaling coefficient produced by two fully connected mappings, and $\tau$ is the corresponding channel threshold. $\delta(\cdot)$ and $\sigma(\cdot)$ denote ReLU and Sigmoid, respectively, and $\odot$ denotes elementwise multiplication.

Soft thresholding is then applied to each channel:

$$
\tilde{R}_{t,c} = \mathrm{sign}\left(R_{t,c}\right)\max\left(\left|R_{t,c}\right| - \tau_c, 0\right). \tag{16}
$$

The threshold $\tau_c$ is broadcast along the temporal dimension of channel $c$. The thresholded response is added to the identity mapping to obtain the front-end output. This process preserves the signs and relative relationships of larger-amplitude responses while shrinking activations near the threshold range, providing both branches with features that have undergone multiscale organization and amplitude regulation.

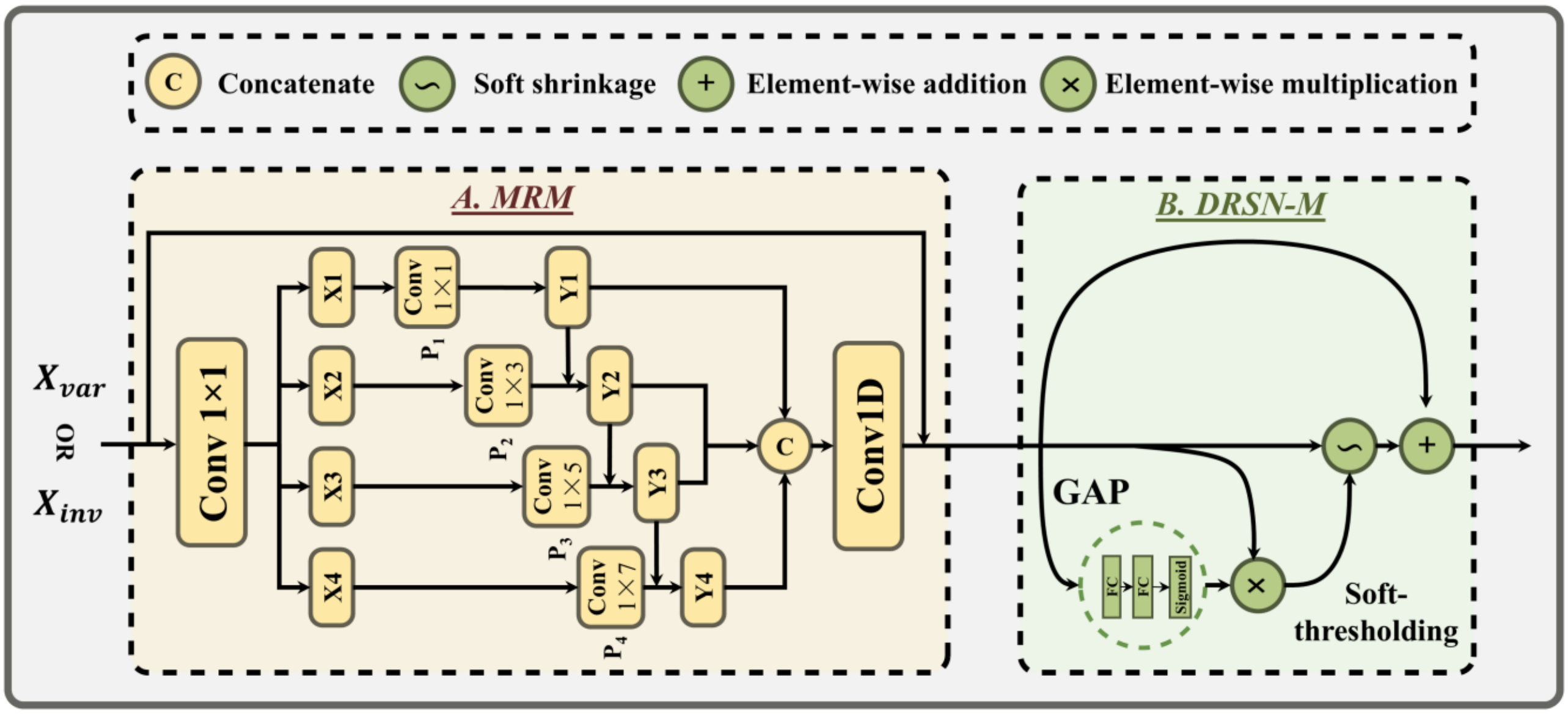

**Fig. 3.** Multiscale residual-shrinkage front end. (A) The four groups use kernel lengths of 1, 3, 5 and 7. (B) Global average pooling (GAP) of absolute residuals provides a scale for each channel. A learned gate adjusts the soft threshold for that channel.

### 3.3.2. Retained-spectrum branch

The retained-spectrum view $x_R$ is reconstructed as a time-domain signal from the retained frequency coefficients. This branch further considers the distribution of responses across positions and channels within the observation window and models contextual relationships among convolutional features. Spatial–channel attention, dilated causal residual convolutions, and a GRU are therefore applied sequentially after the multiscale residual-shrinkage front end.

Let the feature map entering the attention module be

$$U \in \mathbb{R}^{L \times C}$$

where $L$ and $C$ denote the feature-sequence length and the number of channels, respectively. A position gate uses a one-dimensional convolution to generate weights that vary across feature positions:

$$A_s = \sigma\big(\mathrm{Conv}_1(U)\big), \tag{17}$$

Here, $A_s \in \mathbb{R}^{L \times C}$ contains one weight for each position and channel.

In parallel, global average pooling produces a channel descriptor, and two fully connected mappings generate channel weights:

$$a_c = \sigma\big[W_2 \delta\big(W_1 \mathrm{GAP}(U)\big)\big], \tag{18}$$

Here, $a_c \in \mathbb{R}^{C}$ contains the channel weights.

The position and channel gates act separately on the input features, and their outputs are added to obtain

$$\mathcal{A}(U) = U \odot A_s + U \odot a_c. \tag{19}$$

The position gate $A_s$ weights each feature element. The channel gate $a_c$ is broadcast across all positions.

Each of two dilated causal residual convolutional stages is preceded by spatial–channel attention. The stages have 64 and 128 output channels, respectively. Both use a kernel length of 9 and a dilation rate of 2. After dropout at rate 0.2, a 256-unit GRU aggregates the sequence into a single vector,

$$h_R = \mathrm{GRU}_{256}(U_R) \in \mathbb{R}^{256}, \tag{20}$$

Here, $U_R$ is the sequence of features entering the GRU, and $h_R$ is the final representation of the retained-spectrum branch. This feature is passed to the subsequent interaction fusion module and is also the feature on which fixed class-reference regularization acts in the KGS objective.

### 3.3.3. Residual branch

The complementary residual $x_D = x - x_R$ contains signal components excluded from the retained-spectrum reconstruction. This branch uses residual convolutions with different kernel widths to progressively organize local responses and channel recalibration to adjust the contributions of different convolutional channels. After front ends of the same type, the two views therefore develop their own branch representations through different encoding structures.

After its independently parameterized multiscale residual-shrinkage front end, the complementary residual view enters a three-stage residual convolutional encoder. The stages have 64, 128, and 256 output channels and kernel lengths of 16, 9, and 7, respectively. Each stage comprises two one-dimensional convolutions with same padding, batch normalization, and a residual connection. The different kernel widths allow the stages to organize time-domain responses in the residual signal over different local ranges.

A Squeeze-and-Excitation (SE) module is added after each of the first two residual convolutional stages (Hu et al., 2018), using global channel descriptors to recalibrate the current convolutional features. As SE is an established module, its original channel squeeze-and-excitation formulation is used, and its full mathematical definition is not repeated here.

After the third residual convolutional stage, Dropout with a rate of 0.2 is applied, and global average pooling aggregates the convolutional features into a fixed-length representation:

$$h_D = \mathrm{GAP}(U_D) \in \mathbb{R}^{256}, \tag{21}$$

Here, $U_D$ is the feature map produced by the final convolutional stage, and $h_D$ is the output of the complementary residual branch. The two specialized branches thus produce $h_R$ and $h_D$, whose cross-branch relationships are established in the subsequent fusion stage.

### 3.3.4. Forward–reverse fusion and classification

The two independent encoding branches produce

$$h_R, h_D \in \mathbb{R}^{256}$$

where $h_R$ and $h_D$ represent the features obtained by specialized encoding of the two spectral views. Concatenation or elementwise addition alone leaves the relationships between the branches to be formed implicitly by subsequent mappings. To explicitly represent pairwise responses between different feature dimensions across the branches, the outer product of $h_D$ and $h_R$ is first computed:

$$B = h_D {h_R}^{\mathrm{T}} \in \mathbb{R}^{256 \times 256}. \tag{22}$$

Each element

$$B_{ij} = h_{D,i} h_{R,j}$$

directly represents the multiplicative interaction between feature $i$ of $h_D$ and feature $j$ of $h_R$. The two one-dimensional branch representations are therefore expanded into a two-dimensional interaction matrix $B$, allowing combinations of different feature dimensions to enter the subsequent fusion process explicitly.

The outer product establishes pairwise cross-branch relationships, but these interactions remain organized as individual feature coordinates. To further aggregate local responses among neighboring encoded coordinates, the forward–reverse convolution operation in Fig. 2(B) is used. For an input sequence $Q$ organized along feature positions, the operator is defined as

$$\Phi_{\mathrm{FR}}(Q) = \mathrm{ReLU}\left[\begin{matrix} \mathrm{Conv}_{\mathrm{fwd}}(Q) + \\ \mathrm{Rev}\left(\mathrm{Conv}_{\mathrm{bwd}}\left(\mathrm{Rev}(Q)\right)\right) \end{matrix}\right], \tag{23}$$

Here, $\mathrm{Conv}_{\mathrm{fwd}}$ and $\mathrm{Conv}_{\mathrm{bwd}}$ are one-dimensional causal convolutions with independent parameters, a kernel length of 3, and a stride of 1. $\mathrm{Rev}(\cdot)$ reverses the input along the encoded feature-position axis. The reverse path first changes the order of feature positions and then restores the original order after causal convolution. The two convolutional paths can therefore aggregate responses from neighboring feature coordinates in opposite directions.

Both forward and reverse directions are defined along the learned feature-position axis. This axis represents encoded feature coordinates and does not correspond to the temporal direction of the original ECG. Time-domain information from the two input views has already been processed by their respective encoders.

The fusion module further comprises an interaction path and a direct path. The interaction path takes the outer-product matrix $B$ as input, first applies a one-dimensional convolutional mapping, and then uses forward–reverse convolution to organize interaction features. The direct path takes $h_D$ as input, allowing information from the complementary residual branch to enter the final fusion without undergoing the outer-product transformation. The paths are defined as

$$
\begin{gathered}
g_{\mathrm{int}} = \mathrm{GAP}\left[\Phi_{\mathrm{FR}}\left(\mathrm{Conv1D}(B)\right)\right], \\
g_{\mathrm{dir}} = \mathrm{GAP}\left[\mathrm{Conv1D}\left(\Phi_{\mathrm{FR}}\left(\mathrm{Reshape}(h_D)\right)\right)\right].
\end{gathered}
\tag{24}
$$

In the direct path, $h_D$ is reshaped into a $256 \times 1$ feature sequence. The outputs $g_{\mathrm{int}}, g_{\mathrm{dir}} \in \mathbb{R}^{256}$ represent the cross-branch interaction path and the direct path, respectively. The former is built on the outer-product relationship between $h_R$ and $h_D$, whereas the latter preserves a feature pathway from $h_D$ without an outer-product mapping.

The two paths are combined by elementwise addition to form the final fused representation:

$$
h_F = g_{\mathrm{int}} + g_{\mathrm{dir}}, \; h_F \in \mathbb{R}^{256}. \tag{25}
$$

This fusion retains both explicit multiplicative interactions across branches and a direct representation from the complementary residual branch, bringing the two sources of information into the same feature space before the classification head.

Finally, Dropout with a rate of 0.1 is applied to $h_F$, and a fully connected layer produces the pre-softmax activations for the known classes:

$$
\begin{gathered}
h_F^d = \mathrm{Dropout}_{0.1}(h_F), \\
z = W_o h_F^d + b_o, \; p = \mathrm{Softmax}(z).
\end{gathered}
\tag{26}
$$

Here, $W_o$ and $b_o$ are the weight matrix and bias of the classification layer, respectively. $z \in \mathbb{R}^K$ is the pre-softmax activation vector for the $K$ known classes, and $p \in \mathbb{R}^K$ is the corresponding posterior probability vector. During training, $h_R$ and $p$ enter fixed class-reference regularization and the classification-related losses, respectively, in the subsequent KGS objective. Once network training is complete, the activation vector $z$ is used by OpenMax to model class-specific activation tails and reject unknown classes.

## 3.4. Known-class geometry shaping (KGS)

Cross-entropy provides basic supervised discrimination among the known classes. To further organize the within-class structure of the pre-fusion auxiliary features and regulate the predicted posterior distributions of known samples, we introduce fixed class-reference regularization and posterior-concentration regularization in addition to cross-entropy. Together, these terms form the network training objective.

Consider a training batch containing $N$ known-class samples. For sample $i$, the network produces the known-class posterior probability vector $p_i$ and the pre-fusion retained-spectrum GRU feature $h_{R,i}$. The supervised classification loss is defined as

$$
L_{CE} = -\frac{1}{N} \sum_{i=1}^{N} \sum_{k=1}^{K} y_{ik} \log(p_{ik}). \tag{27}
$$

Here, $y_{ik}$ is the one-hot label of sample $i$ for known class $k$, and $p_{ik}$ is the corresponding predicted posterior probability.

To constrain the organization of features within each class in the $h_R$ space, each known class $k$ is assigned a fixed reference vector

$$c_k \in \mathbb{R}^{256}$$

Each $c_k$ is independently sampled from a standard normal distribution and held fixed within a training run, without participating in gradient updates. The reference vector specifies only a class reference position in the $h_R$ space and is independent of the mean activation vector subsequently computed from training activations by OpenMax. Fixed class-reference regularization is defined as

$$L_{ref} = \frac{1}{N \cdot 256} \sum_{i=1}^{N} \left\| h_{R,i} - c_{y_i} \right\|_2^2. \tag{28}$$

Here, $c_{y_i}$ denotes the reference vector for the class of sample $i$. Training samples from the same class share the same reference position. Minimizing $L_{\text{ref}}$ therefore draws their $h_R$ representations toward a common class reference, constraining within-class consistency in the pre-fusion auxiliary features.

In the output space, posterior-concentration regularization further regulates the predicted distributions of known training samples:

$$L_{ent} = -\frac{1}{N} \sum_{i=1}^{N} \sum_{k=1}^{K} p_{ik} \log(p_{ik} + \varepsilon). \tag{29}$$

Here, $\varepsilon > 0$ is a small constant for numerical stability. $L_{\text{ent}}$ acts directly on the complete posterior distribution over the known classes. Minimizing this term with a positive weight reduces the softmax posterior entropy of known training samples and concentrates probability mass on classes with higher responses. This constraint is applied only to known training samples, and its effect on subsequent unknown-class rejection is evaluated experimentally.

The final network training objective is

$$L_{\text{train}} = L_{\text{CE}} + \lambda_{\text{ref}} L_{\text{ref}} + \lambda_{\text{ent}} L_{\text{ent}}. \tag{30}$$

Here, $\lambda_{\text{ref}}$ and $\lambda_{\text{ent}}$ control the contributions of fixed class-reference regularization and posterior-concentration regularization, respectively. We refer to the two weighted regularization terms collectively as the known-class geometry-shaping (KGS) loss.

The three objectives act at different locations in the network: $L_{\text{ref}}$ directly constrains the pre-fusion auxiliary feature $h_R$, whereas $L_{\text{CE}}$ and $L_{\text{ent}}$ act on the final classification posterior $p$. Their gradients jointly update the network parameters through backpropagation. The specific loss weights, the value of $\varepsilon$, and the optimization strategies used in different experiments are given in Section 4.4.3. After model selection, the network parameters are frozen, and its pre-softmax activations are used for subsequent OpenMax modeling.

## 3.5. Rejection with OpenMax

KGS optimizes network representations under known-class supervision, while the training-stage classification output still corresponds to the $K$ known classes. To identify test samples that deviate from the activation distributions of these classes, the parameters of TVTIF-MSBFN are fixed after model selection, and OpenMax is applied in the pre-softmax activation space for post-training rejection (Bendale and Boult, 2016). KGS-OpenMax thus connects known-class representation shaping during training with activation-distribution modeling after training.

Following the standard OpenMax procedure, for each known class $k$, we collect the pre-softmax activation vectors of training samples correctly classified by the original classifier and compute the mean activation vector:

$$\mu_k = \frac{1}{|Z_k|} \sum_{z_i \in Z_k} z_i, \tag{31}$$

Here, $Z_k$ is the set of activations from correctly classified training samples of class $k$, and $\mu_k \in \mathbb{R}^K$ is the mean position of that class in the final activation space. The vector $\mu_k$ is estimated from training-sample activations for OpenMax tail modeling. In contrast, $c_k$ in Section 3.4 is a fixed class reference vector acting on $h_R$. The two vectors therefore belong to different representation spaces and stages of the method.

A Weibull model is then fitted to the tail of each class-specific distance distribution, using the Euclidean–cosine distance between sample activations and the class mean activation. At test time, OpenMax recalibrates the known-class activations according to their deviation from the modeled tails and produces an additional unknown-class response. The specific distance formulation, tail size, activation-recalibration parameters, and numerical handling rules are given in Section 4.4.3.

Applying softmax to the recalibrated $K + 1$-dimensional activation vector yields posterior probabilities for the $K$ known classes and one unknown class. We define the unknown-class probability as the rejection score:

$$s(x) = P_{\mathrm{OM}}(U \mid x), \tag{32}$$

Here, $P_{\mathrm{OM}}(U \mid x)$ is the unknown-class probability assigned to input $x$ by OpenMax.

After the OpenMax tail distributions have been fitted, the rejection threshold is determined using only known-class validation data. For validation sample $x_i$, the predicted label is first obtained from the recalibrated known-class probabilities:

$$\hat{y}_i = \underset{k \in \mathcal{C}_K}{\arg\max}\, P_{\mathrm{OM}}(k \mid x_i). \tag{33}$$

Rejection scores are then collected from correctly predicted known-class validation samples, and their empirical 95th percentile is used as the final threshold:

$$\begin{gathered} S_{\mathrm{corr}} = \{s(x_i) : x_i \in D_{\mathrm{val}}, \hat{y}_i = y_i\}, \\ \tau = Q_{0.95}(S_{\mathrm{corr}}), \end{gathered} \tag{34}$$

Here, $S_{\mathrm{corr}}$ is the set of rejection scores from correctly classified known-class validation samples, $Q_{0.95}(\cdot)$ denotes the empirical 95th percentile, and $\tau$ is the rejection threshold. Correctly classified samples for fitting the training tails are identified using the original classifier output, whereas samples for threshold calibration are selected using the known-class predictions after OpenMax recalibration.

At test time the model assigns the unknown label if $s(x)$ meets the rejection criterion. Otherwise, it predicts the most probable recalibrated known class. Section 4.4.3 specifies the threshold inequality and fallback rules for assigning $U$.

# 4. Experiments

## 4.1. Evaluation design

We separate three questions. How do existing ECG configurations behave when different labels are held out? Which components affect rejection when the split and training budget are fixed? How often does the model reject an unseen diagnosis in new patients? Sections 4.5–4.7 address these questions in order. The controlled comparisons in Section 4.6 provide the primary evidence on the effect of individual components.

## 4.2. Datasets

MIT-BIH contains 48 ambulatory recordings from 47 subjects, sampled at 360 Hz (Moody and Mark, 2001). We use MLII and five annotated beat types: normal (N), atrial premature (A), premature ventricular contraction (V), and left/right bundle branch block (L/R). The corrected MIT-AL subset is specified in Table 1.

CinC2017 provides 8,528 single-lead recordings of 9–61 s at 300 Hz (Clifford et al., 2017). Its labels are normal rhythm (N), atrial fibrillation (AF), other rhythm (O), and noise (~). Segmentation produces 18,356 inputs that inherit their source-record labels.

CPSC2018 contributes 6,877 public 12-lead records sampled at 500 Hz (Liu et al., 2018). We use Lead II for the controlled experiments. The nine labels comprise N, AF, first-degree atrioventricular block (I-AVB), left/right bundle branch block (LBBB/RBBB), premature atrial/ventricular contraction (PAC/PVC), and ST-segment depression/elevation (STD/STE).

PTB-XL supplies 10-s, 12-lead ECGs and a hierarchy of diagnostic labels (Wagner et al., 2020). We use 16,272 records assigned to one diagnostic superclass: normal ECG (NORM), myocardial infarction (MI), ST/T change (STTC), conduction disturbance (CD), or hypertrophy (HYP). Following the open-set task setting of Zhou et al. (2024), HYP is reserved for testing; our local patient partition is specified below.

CPSC2018 includes records with multiple diagnoses (Li and Zhang, 2021). The archived counts match selecting the first positive class in Table 1 order, although record identifiers were unavailable for individual verification. Class holdout applies to the assigned label. A held-out diagnosis can occur as a secondary finding.

**Table 1.** Numbers of beats (MIT-BIH), segments (CinC2017) or records (CPSC2018 and PTB-XL). MIT-AL and PTB-XL show the evaluated splits. CinC2017 and CPSC2018 show the historical partitions before label exclusion.

| Dataset | Class | Train | Validation | Test |
| --- | --- | --- | --- | --- |
| MIT-BIH (MIT-AL) | N | 57,399 | 7,184 | 7,140 |
| | V | 5,548 | 731 | 695 |
| | R | 3,976 | 488 | 503 |
| | A | 0 | 0 | 218 |
| | L | 0 | 0 | 663 |
| CinC2017 | N | 8,308 | 1,501 | 1,056 |
| | AF | 1,246 | 227 | 157 |
| | O | 4,419 | 738 | 614 |
| | ~ | 62 | 20 | 8 |
| CPSC2018 | N | 642 | 92 | 184 |
| | AF | 855 | 122 | 244 |
| | I-AVB | 505 | 72 | 145 |
| | LBBB | 139 | 20 | 40 |
| | RBBB | 1,172 | 168 | 335 |
| | PAC | 381 | 54 | 109 |
| | PVC | 439 | 63 | 125 |
| | STD | 550 | 79 | 157 |
| | STE | 130 | 18 | 37 |
| PTB-XL | NORM | 6,527 | 986 | 1,570 |
| | MI | 1,862 | 237 | 439 |
| | STTC | 1,758 | 233 | 415 |
| | CD | 1,243 | 171 | 295 |
| | HYP | 0 | 0 | 536 |

PTB-XL includes 11,390 training, 1,627 validation and 3,255 test records from 9,813, 1,627 and 3,201 patients, respectively. Section 4.3 lists the separate partitions used for the controlled comparisons.

## 4.3. Preprocessing and class holdout

For MIT-BIH, annotation-aligned windows provide a common temporal reference for comparing beat morphology. Each input contains 99 samples before the R peak, the peak itself, and 200 samples after it: 300 samples (0.833 s), matching the window convention of Zhang et al. (2020). The historical single-label tasks use an approximately 80/10/10 beat split before class holdout.

CinC2017 contains variable-duration recordings (Clifford et al., 2017). Our archived inputs have a fixed length of 4,500 samples (15 s), providing a uniform input dimension and multi-beat rhythm context. They inherit source-record labels. Segmentation precedes the reported random 76.46/13.54/10.00% partition, so source-record and patient exclusivity are not enforced.

For the controlled CPSC2018 experiments, Lead II provides a single-lead evaluation setting, consistent with previous work using this database (Goettling et al., 2024). Our archived inputs contain 6,000 samples (12 s), with a 69.99/10.00/20.01% record split. The 12-s and 15-s lengths are study-specific input settings.

For PTB-XL, we load the released 100-Hz waveforms directly (Wagner et al., 2020), retaining all 12 leads and the full 10 s (1,000 samples per lead). This reduces input length relative to the 500-Hz release and has precedent in PTB-XL benchmarking (Strodthoff et al., 2021). We subtract each lead's temporal median to remove a constant voltage offset without amplitude rescaling; median subtraction has also been used for centering digitized ECG signals (Fortune et al., 2022). This operation does not remove time-varying baseline wander.

The subsequent temporal Fourier partition (Section 3.2) constructs retained-spectrum and residual views independently for each lead. Both components enter the model, yielding two input channels for each single-lead dataset and 24 for PTB-XL.

Patient separation prevents repeated recordings from the same individual from appearing in both development and testing, as emphasized in PTB-XL benchmarking (Strodthoff et al., 2021). Our local split assigns all patients with an HYP record to testing and the remaining multiple-record patients to training; single-record known-class patients fill validation and the remaining test allocation. Table 1 reports the resulting counts. This custom partition, rather than the official benchmark folds, is fixed across all ten local runs.

We exclude held-out labels from training, validation, checkpoint selection and threshold calibration for KGS-OpenMax. We use no generated negatives, proxy unknowns or unlabeled mixtures. At test time we pool the held-out labels into one unknown class (UN). MIT-A, MIT-V, MIT-R and MIT-L hold out the indicated beat type. MIT-AR and MIT-AL hold out A/R and A/L, respectively. CinC-U pools O and noise. CPSC-PAC holds out PAC, and CPSC-U3 pools PAC, LBBB and STE. On PTB-XL, NORM, MI, STTC and CD are known and HYP is unknown. Only PTB-XL enforces separation by patient identifier.

The corrected MIT-AL split contains 66,923 training, 8,403 validation and 9,219 test beats, with no exact waveform duplicates. The test set comprises 7,140 N, 695 V, 503 R, 218 A and 663 L beats. Alignment with source annotations identified an earlier archive labeled MIT-AL that pooled A and R. We use verified A/L assignments for all MIT-AL results (Appendix A).

The shared-checkpoint comparisons in Tables 2 and 4 use separate experiment archives. The four single-label MIT holdouts share the 9,219 test waveforms used in the corrected MIT-AL experiment. MIT-AR uses a separate test set of 17,150 beats, including 1,950 A and 4,967 R beats. For CinC-U, we used the official PhysioNet training records and REFERENCE-v3 labels to separate source recordings before partitioning. This gives 10,430/1,340/1,947 training/validation/test inputs, including 637 unknown test inputs. CPSC-PAC contains 4,313/598/1,286 inputs after exact-waveform exclusion, with 108 PAC test inputs.

In the original CPSC-U3 split, 30 validation and 76 test inputs exactly matched earlier development waveforms. After removing cross-partition waveform duplicates, the controlled experiments used 4,048 training, 562 validation and 1,291 test records, including 185 unknowns.

PTB-XL has disjoint patient identifiers. Four test waveforms matched development inputs, three in training and one in validation. We report results on all 3,255 test records and on 3,251 after excluding these four matches. One identical waveform pair with conflicting labels remains within the test set.

## 4.4. Experimental settings

### 4.4.1. Metrics

Evaluation includes the K known classes and the pooled unknown class. For class i, precision, recall, and F1 are

$$\mathrm{Precision}_i = \frac{\mathrm{TP}_i}{\mathrm{TP}_i + \mathrm{FP}_i}, \tag{35}$$

$$\mathrm{Recall}_i = \frac{\mathrm{TP}_i}{\mathrm{TP}_i + \mathrm{FN}_i}, \tag{36}$$

$$\mathrm{F1}_i = \frac{2 \cdot \mathrm{Precision}_i \cdot \mathrm{Recall}_i}{\mathrm{Precision}_i + \mathrm{Recall}_i}. \tag{37}$$

Macro-F1 and support-weighted F1 are calculated as

$$\mathrm{Macro-F1} = \frac{1}{K+1} \sum_{i=1}^{K+1} \mathrm{F1}_i, \tag{38}$$

$$\mathrm{Weighted-F1} = \sum_{i=1}^{K+1} \frac{n_i}{N} \mathrm{F1}_i. \tag{39}$$

Here $n_i$ is the number of test examples in class i, and N is the total test size. Macro-F1 gives the same weight to each class, including UN. Weighted F1 gives greater weight to more frequent classes. Reporting both reveals how class imbalance affects the summary.

Accuracy is the fraction of correct decisions among all test examples. Unknown recall is the fraction of held-out examples rejected. The known-class false rejection rate (FRR) is the fraction of known examples assigned to UN. We report both rates when predictions allow, since a less selective threshold can increase unknown recall by sacrificing known-class coverage.

### 4.4.2. Comparators and information access

The framework comparison uses TVTIF-MSBFN with OpenMax (Bendale and Boult, 2016), Entropy-Awareness (EA, Wang et al., 2023), G-OpenMax (Ge et al., 2017), a convolutional prototype network (Yang et al., 2022, labeled CPL in our experiments), OWCE (Zhou et al., 2024) or KGS-OpenMax. Each comparator retains its own training assumptions. In particular, G-OpenMax uses generated proxy unknowns.

The archived backbones include ResNet-50 (Anand et al., 2024), ResGRU (Yang et al., 2024), ResAttention (Hammad et al., 2021), RepLKNet (Ding et al., 2022), iTransformer (Y. Liu et al., 2024), IB-LSTM (Feng and Fan, 2022) and AFSense-ECG (Ukil et al., 2022). Their training and rejection procedures differ, including fixed-threshold maximum softmax probability (MSP) in several configurations. The archived tables describe complete configurations. Table 7 isolates architectural changes.

For the score comparisons, we keep the trained representation fixed within a task and seed. LogitGap-full uses all $K - 1$ gaps (Liang et al., 2025). LTS@95 fixes the percentile at 95 (Djurisic et al., 2025). COSTARR-Q95 replaces the original calibration in Rabinowitz et al. (2025) with the 95th percentile of scores from correctly classified known validation inputs. OpenMax on the same checkpoint provides the reference for each comparison.

We also implement Additive FIM Trace (Nguyen et al., 2026) and RAS+Energy (Guglielmo and Masana, 2026) for ECGs. For Additive FIM we use at most $K - 1$ nonzero discriminant or principal directions, with a negative projected-magnitude term and a positive residual term. Training data determine their variance matching. RAS uses the authors’ sorting and rank-replacement procedure. We use the shifted logits for both energy scoring and known-label prediction.

### 4.4.3. Optimization and rejection calibration

We train with cross-entropy (CE) and the KGS terms, excluding layer-declared kernel penalties. We set $\varepsilon = 10^{-6}$ in the entropy term and sample unnormalized reference vectors from a standard normal distribution. For the original class-holdout experiments, Adam starts at $10^{-3}$ and reduces the learning rate tenfold to a floor of $10^{-5}$. Known validation examples determine the checkpoint. Default weights are $\lambda_{\text{ref}} = \lambda_{\text{ent}} = 0.5$.

The historical CPSC-U3 experiment uses seed 42 and batch size 16. CE initialization allows 40 epochs at an initial rate of $10^{-3}$ with early-stopping patience 10. Refinement resets Adam to $10^{-4}$, uses $\lambda_{\text{ref}}=\lambda_{\text{ent}}=0.05$ and gradient-norm clipping at 5, and allows eight epochs with patience five. Both stages select checkpoints by known-validation Macro-F1, breaking ties within $10^{-7}$ by lower validation CE, and reduce the learning rate tenfold after three non-improvements, down to $10^{-5}$. The selected epochs are 16 and 3, respectively. Reference vectors use NumPy default_rng(seed + 7001). The implementation uses Python 3.9.18, TensorFlow 2.10.1, and an NVIDIA RTX 5060 Laptop GPU with 8 GB memory.

For Tables 7–9, we train a PyTorch implementation on the deduplicated split. Each architecture starts from scratch with a CE phase of up to 40 epochs, batch size 16 and Adam at $10^{-3}$. We apply the same validation and early-stopping criteria as above. Refinement resets Adam to $10^{-4}$ for eight epochs in single precision with gradient-norm clipping at 5. Each active penalty has weight 0.05. Within each seed, the loss and placement comparisons share the CE checkpoint, reference vectors, minibatch order and initial dropout random state. The structural comparisons use seed 42. The other comparisons use seeds 42–44. Each rejection rule uses its own threshold estimated from correctly classified known validation examples.

Corrected MIT-AL comparisons use TensorFlow 2.10.1, batch size 128, and seeds 42–46 with fixed hyperparameters and partitions. Entropy-Awareness and CPL allow 40 epochs with patience 10; Adam starts at $10^{-3}$ and decreases tenfold after three non-improvements to $10^{-5}$. Checkpoints maximize known-validation Macro-F1, with CE breaking ties within $10^{-7}$. OWCE uses two 10-epoch stages, restoring the validation-selected first-stage checkpoint before the second. Thresholds use the 95th percentile of scores from correctly classified known-validation samples, requiring at least five: discriminator unknown probability for Entropy-Awareness, minimum squared prototype distance for CPL, and one minus maximum softmax probability for OWCE. Scores strictly above the threshold are rejected.

The MIT-AL Entropy-Awareness implementation adapts Wang et al. (2023) with one joint prototypical update and unnormalized negative squared prototype distances. It omits separate support adaptation and distance L2 normalization; the reported results characterize this adaptation.

For PTB-XL, KGS-OpenMax configurations use batch size 64, at most 40 epochs, patience 10, and both KGS weights set to 0.5. Adam starts at $10^{-3}$, is set to $10^{-4}$ after epoch 4, and otherwise decreases tenfold after three validation non-improvements, with a $10^{-5}$ floor. Checkpoint selection uses the same Macro-F1/CE rule as CPSC-U3. Reference generation uses default_rng(seed + 7001), with dimension matched to the backbone's auxiliary feature.

OpenMax fits a Weibull distribution with location fixed at zero to the ten largest class-specific distances. The Euclidean–cosine distance is

$$d_k(z) = \frac{\|z-\mu_k\|_2}{200} + 1 - \frac{z^{\mathrm{T}}\mu_k}{\|z\|_2\|\mu_k\|_2}.$$

CPSC-U3 sets the cosine-distance term to zero when the norm product is at most $10^{-12}$; PTB-XL replaces undefined cosine distances with zero. Tail fitting requires correctly classified training activations. If none exist for a class, PTB-XL uses all its training activations, whereas CPSC-U3 stops. With $\alpha=1$, only the class $k^*$ with the highest original activation is recalibrated. Writing $\omega$ for its fitted Weibull cumulative probability gives

$$\hat{z}_{k^*} = z_{k^*}(1-\omega), \hat{z}_U = z_{k^*}\omega.$$

Other known activations are unchanged. softmax over the $K+1$ recalibrated activations yields the unknown score in Eq. (32). Training-tail membership uses original-classifier predictions, while validation correctness uses recalibrated known-class predictions, as specified in Section 3.5.

Threshold calibration follows Eq. (34). CPSC-U3 requires at least five correctly classified known-validation samples (482 in the retained run), stops if this minimum is not met, and rejects when $s(x)>\tau$. PTB-XL falls back to all known-validation scores when fewer than five are correct, clips $\tau$ to $[10^{-6}, 1-10^{-6}]$, and rejects when $s(x)\geq\tau$. The maximum-softmax-probability (MSP) configuration in Table 9 uses one minus the largest known-class softmax probability as its rejection score. Models and thresholds are frozen before testing; the calibration quantile does not prescribe the rejection rate on each test class.

For the additional MIT, CinC-U and CPSC-PAC score comparisons, we use seed 42, Adam with an initial learning rate of $10^{-3}$, up to 40 epochs, patience 10 and both regularization weights set to 0.5. Batch sizes are 128 for MIT and 16 for the other two datasets. We maximize known-validation macro-F1, breaking ties by cross-entropy, and calibrate each score at the 95th percentile among correctly classified known validation examples.

For the CPSC-U3 score comparison in Table 4, we use the deduplicated partition and seeds 42–44. After up to 40 cross-entropy epochs and eight refinement epochs with both weights set to 0.05, we fit a multinomial logistic classifier to the frozen fused features. We standardize using training statistics and use L-BFGS with $C = 1$, no class weighting and at most 1,000 iterations. All scores use the same fitted head within each seed. Tables 7–9 instead use the end-to-end classifier without this refit.

We report means and sample standard deviations (SDs) across seeds on a fixed split for each protocol. We calculate percentage-point differences from unrounded scores when predictions are available.

## 4.5. Class-holdout results and error analysis

### 4.5.1. Frameworks and backbones

In the historical comparisons in Table 2, KGS-OpenMax gave the highest weighted F1 on all six tasks and the highest macro-F1 on five. On MIT-L, OpenMax had higher macro-F1 (80.14% vs. 79.23%) despite lower weighted F1 (91.02% vs. 93.01%). In the separate comparison of rejection scores on fixed checkpoints, LogitGap-full had the highest macro-F1 on MIT-V and MIT-L. On CPSC-PAC, COSTARR-Q95 reached 60.19% compared with 58.82% for OpenMax. Only two correctly classified STE training examples were available for the OpenMax tail fit in that run.

**Table 2.** Frameworks and rejection scores by task (%). M-F1 and W-F1 denote macro-F1 and weighted F1. All entries are single runs. Bold and underlining mark the highest and second-highest distinct scores within each block.

| Method | CinC-U | | MIT-A | | MIT-V | | MIT-L | | MIT-R | | CPSC-PAC | |
| --- | --- | --- | --- | --- | --- | --- | --- | --- | --- | --- | --- | --- |
| | **M-F1** | **W-F1** | **M-F1** | **W-F1** | **M-F1** | **W-F1** | **M-F1** | **W-F1** | **M-F1** | **W-F1** | **M-F1** | **W-F1** |
| **A. Historical framework configurations** | | | | | | | | | | | | |
| OpenMax | 59.45 | $\underline{65.64}$ | 75.89 | 95.37 | 80.28 | 91.63 | **80.14** | 91.02 | 78.88 | 90.82 | 60.49 | 66.73 |
| EA | 43.04 | 56.85 | 83.65 | 97.03 | $\underline{81.91}$ | 91.98 | 76.58 | 90.83 | $\underline{84.58}$ | $\underline{94.58}$ | $\underline{63.11}$ | 69.47 |
| G-OpenMax | 60.07 | 61.68 | 85.52 | 96.20 | 80.82 | 90.23 | 78.00 | 90.18 | 79.82 | 92.21 | 61.38 | 68.25 |
| CPL | $\underline{61.39}$ | 64.41 | 79.95 | 95.09 | 79.37 | 91.54 | 78.44 | $\underline{91.55}$ | 81.35 | 92.35 | 59.11 | 67.07 |
| OWCE | 57.05 | 61.68 | $\underline{86.55}$ | $\underline{97.36}$ | 81.85 | $\underline{92.28}$ | 78.00 | 91.18 | 69.62 | 90.99 | 60.58 | $\underline{70.61}$ |
| KGS-OpenMax (ours) | **63.40** | **67.15** | **89.29** | **97.57** | **84.27** | **93.33** | $\underline{79.23}$ | **93.01** | **86.50** | **95.32** | **64.26** | **71.93** |
| **B. Rejection scores on the same KGS checkpoint per task** | | | | | | | | | | | | |
| LogitGap-full | 60.65 | 64.38 | 74.13 | 94.26 | **82.10** | **93.09** | **76.81** | **90.16** | $\underline{80.50}$ | $\underline{91.97}$ | $\underline{59.84}$ | $\underline{68.52}$ |
| LTS@95 | 60.79 | $\underline{65.22}$ | 70.35 | 93.63 | 67.38 | 90.97 | 70.98 | 89.37 | 72.92 | 90.25 | 56.96 | 66.70 |
| COSTARR-Q95 | **61.39** | **65.39** | $\underline{75.36}$ | $\underline{94.37}$ | 69.55 | 91.53 | $\underline{76.37}$ | 89.91 | **80.66** | **92.06** | **60.19** | **68.62** |
| Additive FIM | 53.96 | 59.12 | 73.28 | 93.57 | $\underline{72.20}$ | 88.58 | 68.48 | 88.25 | 60.85 | 89.00 | 55.60 | 64.68 |
| RAS+Energy | 57.29 | 61.69 | 68.20 | 93.00 | 56.44 | 87.46 | 50.23 | 86.47 | 60.80 | 88.93 | 57.69 | 67.86 |
| KGS + OpenMax | $\underline{61.15}$ | 65.21 | **76.36** | **94.54** | 70.00 | $\underline{91.70}$ | 76.32 | $\underline{89.99}$ | **80.66** | **92.06** | 58.82 | 67.77 |

EA denotes Entropy-Awareness. The two blocks use different runs or partitions (Section 4.3). In block B, only the scoring rule changes for a given task. This block uses the source-record-disjoint CinC-U split.

Backbone rankings varied with the held-out class (Table 3). IB-LSTM gave the highest macro-F1 on MIT-V, and ResAttention led both metrics on MIT-L. Of the 64 score pairs in Tables 3 and 5, 25 match saved notebook outputs and four can be recalculated from Fig. 4.

**Table 3.** Archived backbone configurations (%). Each value is a single-run estimate. Bold and underlining identify the two highest distinct entries per column. An asterisk marks an F1 pair matched to a notebook output. A dagger marks a pair recalculated from Fig. 4. Unmarked pairs have incomplete provenance.

| Method | CinC-U | | MIT-A | | MIT-V | | MIT-L | | MIT-R | | CPSC-PAC | |
| --- | --- | --- | --- | --- | --- | --- | --- | --- | --- | --- | --- | --- |
| | **M-F1** | **W-F1** | **M-F1** | **W-F1** | **M-F1** | **W-F1** | **M-F1** | **W-F1** | **M-F1** | **W-F1** | **M-F1** | **W-F1** |
| ResNet-50 | 57.76 | 64.02 | 76.96* | 95.93 | 83.21 | 91.46 | 82.15* | $\underline{93.25}$ | $\underline{84.04}$ | 93.75 | 56.53 | 63.05 |
| ResGRU | 56.58 | 62.18 | 78.59* | 95.98 | 79.84 | 90.77 | 75.76* | 91.12 | 73.08 | 93.27 | 52.60 | 59.64 |
| ResAttention | 54.01 | 61.58 | 79.63 | 95.47 | 83.52 | 91.41 | **87.95*** | **95.05** | 83.44 | 93.37 | 61.62 | 67.01 |
| RepLKNet | $\underline{60.98}$ | $\underline{65.90}$ | $\underline{80.40*}$ | $\underline{96.34}$ | 84.02 | $\underline{92.55}$ | 76.38* | 90.75 | 78.60 | $\underline{94.08}$ | $\underline{64.01}$ | $\underline{69.02}$ |
| iTransformer | 57.05 | 61.68 | 61.30* | 90.56 | 79.79* | 90.86 | $\underline{83.87*}$ | 92.78 | 83.02* | 93.94 | 61.71 | 69.01 |
| IB-LSTM | 57.83 | 63.19 | 78.51* | 95.93 | **85.26*** | 92.34 | 80.36* | 91.21 | 80.39* | 91.57 | 59.36 | 64.40 |
| AFSense-ECG | 58.93 | 63.74 | 74.90 | 91.51 | 75.96* | 91.51 | 74.36* | 91.62 | 80.25 | 92.11 | 48.25 | 53.23 |
| TVTIF-MSBFN (ours) | **63.40** | **67.15** | **89.29†** | **97.57** | $\underline{84.27†}$ | **93.33** | 79.23 | 93.01 | **86.50** | **95.32** | **64.26** | **71.93** |

### 4.5.2. Multiple held-out labels

On the historical CPSC-U3 split, the cross-entropy checkpoint with OpenMax scored 71.29% macro-F1 and 72.04% weighted F1 (Table 4). After additional training with both penalties, the scores increased by 1.21 and 1.28 points. This comparison changes the training budget as well as the objective. Table 9 controls for both training time and initialization.

On the corrected MIT-AL split, CPL and OWCE averaged 74.33% and 73.83% macro-F1 over five seeds. Their mean unknown recalls differed by 9.72 points (Appendix A). The local EA adaptation described in Section 4.4.3 rejected 4.90% of unknown beats. The five-seed comparison covers these three baselines.

**Table 4.** Multiple held-out classes (%). Bold and underlining indicate the highest and second-highest distinct scores within each block and column. A dash indicates an unavailable or unverified result.

| **Method** | **MIT-AR** | | **MIT-AL** | | **CPSC-U3** | |
|---|---|---|---|---|---|---|
| | **M-F1** | **W-F1** | **M-F1** | **W-F1** | **M-F1** | **W-F1** |
| **A. Historical MIT-AR and CPSC-U3 configurations, with corrected MIT-AL baselines** | | | | | | |
| OpenMax | <u>88.17</u> | <u>84.68</u> | — | — | — | — |
| EA (local) | 65.01 | 48.63 | 62.15±2.75 | 84.30±0.82 | 30.74 | 30.49 |
| G-OpenMax | 87.66 | 82.68 | — | — | 67.10 | 68.21 |
| CPL | 60.45 | 47.34 | **74.33±2.94** | **90.30±0.86** | 68.49 | 69.31 |
| OWCE | 66.16 | 58.17 | <u>73.83±3.85</u> | <u>89.25±0.87</u> | 67.78 | 68.58 |
| CE + OpenMax | — | — | — | — | <u>71.29</u> | <u>72.04</u> |
| KGS-OpenMax (ours) | **90.43** | **87.61** | — | — | **72.50** | **73.32** |
| **B. Rejection scores on shared KGS checkpoints** | | | | | | |
| LogitGap-full | 87.75 | 83.45 | **84.19** | **92.81** | <u>63.86±9.64</u> | <u>64.56±8.57</u> |
| LTS@95 | 75.05 | 69.68 | <u>80.68</u> | <u>91.90</u> | 63.00±9.31 | 63.71±8.29 |
| COSTARR-Q95 | **88.64** | **84.53** | 80.22 | 90.85 | **64.89±10.52** | **65.59±9.53** |
| Additive FIM | 73.90 | 56.91 | 69.08 | 86.33 | 61.29±10.16 | 62.09±8.92 |
| RAS+Energy | 57.80 | 44.14 | 70.61 | 85.77 | 47.26±25.95 | 47.74±26.35 |
| KGS + OpenMax | <u>88.46</u> | <u>84.27</u> | 80.65 | 91.02 | 63.72±9.62 | 64.36±8.56 |

A. MIT-AR and CPSC-U3 are historical single runs. MIT-AL gives mean ± sample SD over five runs for three corrected baselines. B. MIT-AR and MIT-AL are single runs. CPSC-U3 uses the deduplicated split and a refitted head (three seeds). The two CPSC-U3 blocks and the end-to-end ablation in Table 9 use different protocols.

In the matched score comparison, LogitGap-full gave the highest macro-F1 on MIT-AL. With the refitted CPSC-U3 head, COSTARR-Q95 averaged 64.89% macro-F1 compared with 63.72% for OpenMax. The difference of 1.17 points was small relative to the respective SDs of 10.52 and 9.62 points. On the historical split, TVTIF-MSBFN led the configurations in Table 5, which differ in their training and rejection procedures.

**Table 5.** Archived backbone configurations with multiple held-out classes (%, single runs). Bold and underlining mark the highest and second-highest distinct scores. As in Table 3, * marks a pair matched to a notebook output and † a pair recalculated from Fig. 4. Unmarked pairs have incomplete provenance.

| **Method** | **MIT-AR** | | **CPSC-U3** | |
|---|---|---|---|---|
| | **M-F1** | **W-F1** | **M-F1** | **W-F1** |
| ResNet-50 | 88.17 | 84.68 | 53.62* | 58.41 |
| ResGRU | 87.11 | 82.17 | 35.31* | 40.59 |
| ResAttention | 89.86* | 84.41 | 58.74* | 62.32 |
| RepLKNet | 78.69 | 67.24 | 61.23* | 63.25 |
| iTransformer | 61.13 | 68.11 | <u>61.49*</u> | <u>63.78</u> |
| IB-LSTM | 78.91 | 72.04 | 47.72* | 52.76 |
| AFSense-ECG | <u>90.14</u> | <u>85.25</u> | 59.40* | 62.87 |
| TVTIF-MSBFN (ours) | **90.43†** | **87.61** | **72.50†** | **73.32** |

### 4.5.3. Where do the missed unknowns go?

Figure 4 shows how rejection errors differ across labels. In the historical CPSC-U3 run, 73 of 186 unknown records were rejected (39.25% recall). The model also rejected 120 of 1,190 known records (10.08%). Normal rhythm was the most frequent prediction for a missed unknown. RBBB accounted for the largest number of false rejections among known classes.

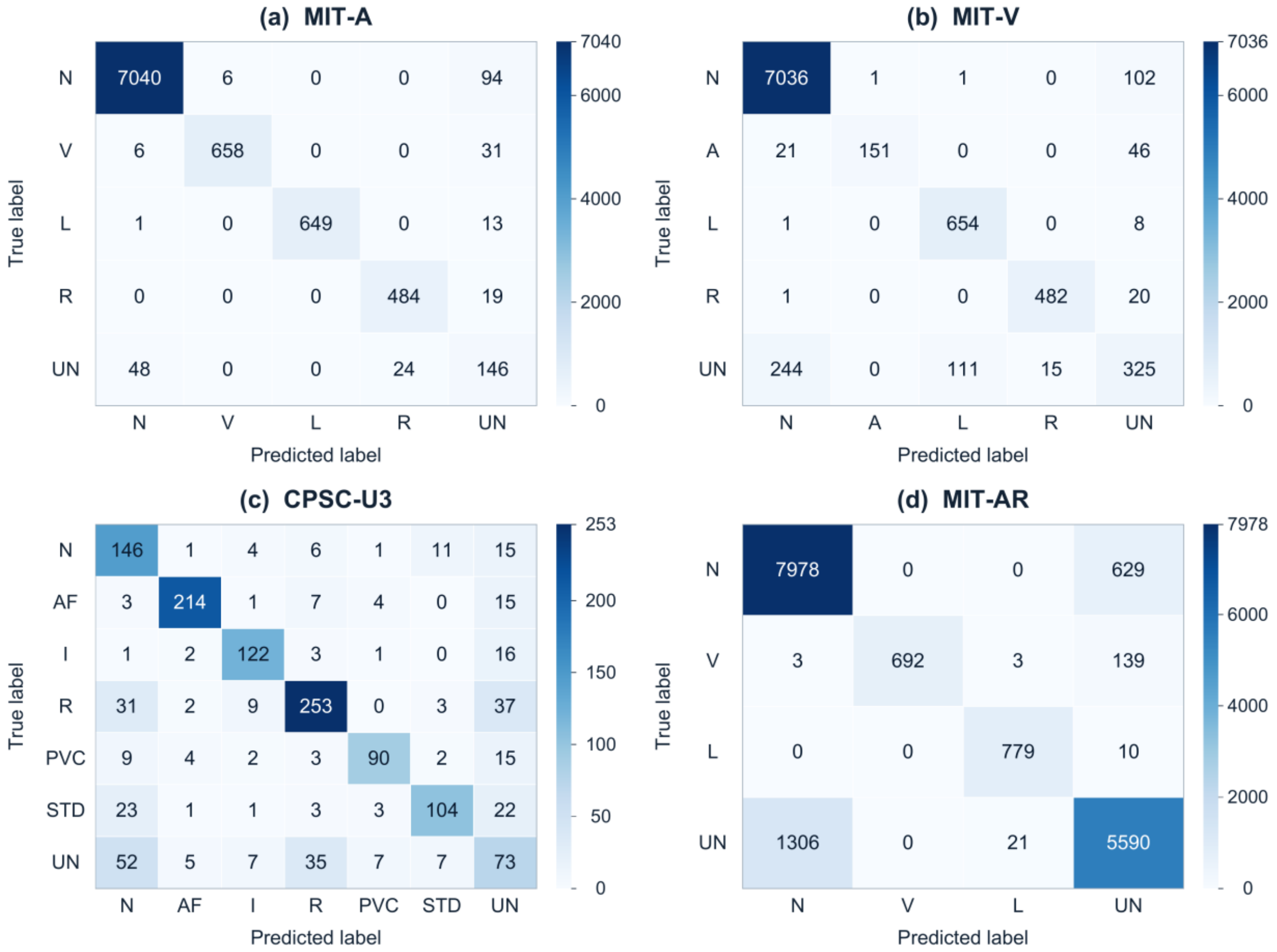

**Fig. 4.** Historical confusion matrices for (a) MIT-A (9,219 beats), (b) MIT-V (9,219 beats), (c) CPSC-U3 (1,376 records) and (d) MIT-AR (17,150 beats). Rows show true labels and columns show predictions. Each panel has its own count scale. UN pools the held-out labels. In (c), I and R denote I-AVB and RBBB. The CPSC-U3 panel uses the historical split with waveform overlap.

Separating the unknown class by its original labels exposes two different errors (Table 6). Among 40 LBBB records, 23 were classified as RBBB. Among 37 STE records, 22 were labeled normal. Rejection ranged from 21.62% for STE to 48.62% for PAC. The pooled recall masks a more than twofold difference in the detection rates of these classes.

**Table 6.** Predictions for the three held-out CPSC-U3 classes in Fig. 4c. Each cell gives the count and percentage within the true class. UN denotes rejection. Source labels are used only for error analysis.

| Prediction | PAC (n = 109) | LBBB (n = 40) | STE (n = 37) |
| --- | --- | --- | --- |
| N | 29 (26.61) | 1 (2.50) | 22 (59.46) |
| AF | 3 (2.75) | 1 (2.50) | 1 (2.70) |
| I-AVB | 6 (5.50) | 1 (2.50) | 0 (0.00) |
| RBBB | 6 (5.50) | 23 (57.50) | 6 (16.22) |
| PVC | 5 (4.59) | 2 (5.00) | 0 (0.00) |
| STD | 7 (6.42) | 0 (0.00) | 0 (0.00) |
| UN | 53 (48.62) | 12 (30.00) | 8 (21.62) |

## 4.6. Controlled experiments on CPSC-U3

Tables 7–9 use the same 1,291 test records after waveform deduplication. The complete model at seed 42 is shared across all three tables. Tables 8 and 9 also include seeds 43 and 44. Repeated rows share the same predictions.

### 4.6.1. Input partition and fusion

Each architecture received fresh cross-entropy training and the same eight-epoch refinement schedule. Replacing interaction fusion with concatenation and a 512-to-256 linear projection reduced macro-F1 by 13.14 points. Unknown recall fell from 41.08% to 8.65%, while the rate of rejecting known records also fell. The concatenation model thus accepted more of both groups. Feeding both branches half of the original input preserved their sum but reduced macro-F1 by 5.91 points. The architecture comparisons cover a single seed.

**Table 7.** Structural ablations on deduplicated CPSC-U3 (%, seed 42). All rows use OpenMax. Bold and underlining indicate the best and second-best distinct values. A lower known-class false rejection rate (FRR) is better.

| Configuration | Macro-F1 | Weighted F1 | Accuracy | UN recall | Known FRR |
| --- | --- | --- | --- | --- | --- |
| No multiscale front ends | <u>68.18</u> | <u>68.58</u> | <u>68.55</u> | 29.73 | 10.13 |
| No residual-branch SE | 66.22 | 66.90 | 67.31 | <u>30.81</u> | 10.13 |
| No spatial–channel attention | 61.47 | 62.13 | 63.21 | 18.92 | 9.31 |
| Concatenation replaces fusion | 57.28 | 57.94 | 60.73 | 8.65 | **4.52** |
| Two copies of half the input | 64.51 | 65.44 | 66.77 | 17.30 | <u>7.41</u> |
| Complete TVTIF-MSBFN | **70.42** | **70.53** | **69.79** | **41.08** | 11.84 |

### 4.6.2. Placement of the class reference

We applied the class reference to the retained feature $h_R$, the residual feature $h_D$ or both. Both vectors have 256 dimensions. When both were regularized, we averaged the two reference losses to keep their total weight fixed. Across three seeds, the difference between the highest and lowest mean macro-F1 was 0.85 points, smaller than the variation across seeds within each setting.

**Table 8.** Location of reference regularization on deduplicated CPSC-U3 (%). The cross-entropy checkpoint, minibatch order and refinement budget are identical within each seed.

| Feature | Macro-F1 | Weighted F1 | Accuracy | UN recall | Known FRR |
| --- | --- | --- | --- | --- | --- |
| **A. Matched comparison at seed 42** | | | | | |
| Residual | 68.79 | 68.93 | 68.40 | 37.84 | **10.04** |
| Both (mean loss) | <u>70.03</u> | <u>70.13</u> | <u>69.40</u> | <u>39.46</u> | 11.93 |
| Retained (ours) | **70.42** | **70.53** | **69.79** | **41.08** | <u>11.84</u> |
| **B. Mean ± sample SD across seeds 42, 43 and 44** | | | | | |
| Residual | 67.76 ± 2.72 | 68.00 ± 2.43 | 67.96 ± 2.16 | 31.35 ± 7.43 | **10.07 ± 0.41** |
| Both (mean loss) | <u>68.49 ± 3.34</u> | <u>68.69 ± 3.05</u> | <u>68.63 ± 2.64</u> | <u>32.43 ± 9.09</u> | <u>10.37 ± 1.40</u> |
| Retained (ours) | **68.61 ± 3.37** | **68.85 ± 3.04** | **68.73 ± 2.68** | **33.69 ± 8.92** | 10.64 ± 1.06 |

Retained and residual denote $h_R$ and $h_D$, respectively. Bold and underlining identify the best and second-best distinct values per block. Lower known FRR is better. The retained row is the full OpenMax model in Table 9.

### 4.6.3. Training objective and rejection score

Starting from the same cross-entropy (CE) checkpoint, we trained each objective for eight more epochs. Compared with CE continuation, the full objective changed macro-F1 by +0.05, +0.88 and −0.52 points at seeds 42, 43 and 44. The mean change was +0.14 points. The reference penalty alone yielded the highest mean macro-F1 (68.87%). The sign change across seeds limits the evidence for an additional gain from combining both penalties.

**Table 9.** Matched training objectives and rejection rules on deduplicated CPSC-U3 (%). The last two rows in each block use identical network weights. Bold and underlining identify the best and second-best distinct values per block.

| Training + rejection | Macro-F1 | Weighted F1 | Accuracy | UN recall | Known FRR |
| --- | --- | --- | --- | --- | --- |
| **A. Matched comparison at seed 42** | | | | | |
| CE + OpenMax | <u>70.36</u> | <u>70.46</u> | **69.87** | 38.92 | <u>10.94</u> |
| CE, ref + OpenMax | 70.23 | 70.37 | 69.64 | <u>40.00</u> | 11.84 |
| CE, ent + OpenMax | 68.79 | 68.93 | 68.40 | 37.84 | **10.04** |
| Full + MSP | 68.41 | 68.42 | 68.40 | 27.03 | <u>10.94</u> |
| Full + OpenMax | **70.42** | **70.53** | <u>69.79</u> | **41.08** | 11.84 |
| **B. Mean ± sample SD across seeds 42, 43 and 44** | | | | | |
| CE + OpenMax | 68.48 ± 4.03 | 68.68 ± 3.68 | 68.68 ± 3.19 | <u>32.25 ± 10.17</u> | 10.31 ± 0.55 |
| CE, ref + OpenMax | **68.87 ± 3.32** | **69.02 ± 3.09** | **69.04 ± 2.49** | **33.69 ± 8.69** | <u>10.13 ± 1.64</u> |
| CE, ent + OpenMax | 67.82 ± 2.63 | 68.06 ± 2.31 | 68.04 ± 2.04 | 31.35 ± 7.43 | **9.98 ± 0.55** |
| Full + MSP | 67.20 ± 2.33 | 67.41 ± 2.00 | 67.70 ± 1.77 | 24.86 ± 2.48 | 10.43 ± 1.38 |
| Full + OpenMax | <u>68.61 ± 3.37</u> | <u>68.85 ± 3.04</u> | <u>68.73 ± 2.68</u> | **33.69 ± 8.92** | 10.64 ± 1.06 |

Ref and ent denote the class-reference and posterior entropy penalties. Full combines CE and both penalties. MSP uses one minus the maximum softmax probability. UN denotes unknown. Lower known FRR is better.

Changing only the rejection score produced a larger difference. OpenMax increased mean macro-F1 by 1.41 points and weighted F1 by 1.43 points over MSP. It rejected 33.69 ± 8.92% of unknown records compared with 24.86 ± 2.48% for MSP. The corresponding known-class false rejection rates were 10.64 ± 1.06% and 10.43 ± 1.38%. Even with OpenMax, approximately two thirds of held-out records were assigned a known label.

## 4.7. PTB-XL evaluation with disjoint patient identifiers

We evaluated hypertrophy (HYP) as the unknown diagnosis, holding patient assignments fixed across ten seeds. Our training, validation and test sets contained 9,813, 1,627 and 3,201 patients, respectively. Zhou et al. (2024) reported 9,759, 1,627 and 3,255 patients for the same record counts. Their patient assignments, preprocessing and rejection procedure differ from ours. Table 10 separates the published values from the local results.

**Table 10.** PTB-XL results (%). Published values are shown as reported. Local values give mean ± sample SD over seeds 1–10. Bold and underlining indicate the two highest distinct means within blocks A and B separately.

| Model or score | Macro-F1 | Weighted F1 | Accuracy | HYP recall |
| --- | --- | --- | --- | --- |
| **A. Published PTB-XL results from Zhou et al. (2024, Table 6)** | | | | |
| sCL-ST | 54.49 ± 0.71 | 59.84 ± 0.68 | — | — |
| OpenMax | 56.71 ± 1.03 | 61.56 ± 0.81 | — | — |
| DCLN | 57.52 ± 0.94 | 62.28 ± 0.72 | — | — |
| UNEST | 57.44 ± 0.91 | 61.75 ± 0.84 | — | — |
| CIDER | 57.23 ± 0.86 | 61.95 ± 0.76 | — | — |
| Zhou et al., ResNet | <u>61.31 ± 0.70</u> | 65.18 ± 0.63 | — | — |
| Zhou et al., CRNN | 61.28 ± 0.49 | <u>65.34 ± 0.45</u> | — | — |
| Zhou et al., Inception | **61.74 ± 0.92** | **65.49 ± 0.83** | — | — |
| **B. Local configurations on 3,255 test records (ten seeds)** | | | | |
| AFSense-ECG + KGS-OpenMax | 59.68 ± 1.11 | 64.61 ± 0.88 | 67.00 ± 0.70 | 15.69 ± 2.53 |
| iTransformer + KGS-OpenMax | 59.78 ± 0.86 | 64.61 ± 0.76 | 66.92 ± 0.62 | 15.50 ± 2.86 |
| RepLKNet + KGS-OpenMax | **60.83 ± 0.48** | <u>65.55 ± 0.41</u> | **67.89 ± 0.26** | 15.37 ± 2.09 |
| AFSense-ECG + CPL | 56.50 ± 0.56 | 62.24 ± 0.47 | 65.80 ± 0.40 | 7.99 ± 0.94 |
| AFSense-ECG + EA | 52.09 ± 0.80 | 58.06 ± 0.81 | 61.12 ± 0.78 | 5.75 ± 2.25 |
| TVTIF + LogitGap-full | 60.67 ± 0.93 | 65.45 ± 0.76 | <u>67.77 ± 0.65</u> | <u>16.31 ± 2.02</u> |
| TVTIF + LTS@95 | 60.04 ± 0.80 | 64.73 ± 0.69 | 67.15 ± 0.51 | 15.13 ± 2.28 |
| TVTIF + COSTARR-Q95 | 60.51 ± 0.91 | 65.27 ± 0.72 | 67.64 ± 0.56 | 15.21 ± 1.82 |
| TVTIF + Additive FIM | 56.46 ± 1.79 | 62.25 ± 1.45 | 66.18 ± 0.97 | 6.46 ± 3.39 |
| TVTIF + RAS+Energy | 58.90 ± 1.17 | 63.99 ± 0.89 | 66.82 ± 0.67 | 12.24 ± 1.97 |
| TVTIF + OpenMax (ours) | <u>60.77 ± 0.83</u> | **65.56 ± 0.68** | <u>67.77 ± 0.42</u> | **17.20 ± 2.45** |
| **C. Sensitivity analysis on 3,251 test records (same checkpoints)** | | | | |
| TVTIF + OpenMax (ours) | 60.73 ± 0.83 | 65.51 ± 0.68 | 67.73 ± 0.42 | 17.20 ± 2.45 |

A dash means the metric is not included in the cited comparison. TVTIF abbreviates TVTIF-MSBFN trained with KGS. The six TVTIF rows in B share the same ten checkpoints. C excludes four development matches from the test predictions without retraining.

The proposed method achieved 60.77% macro-F1 and 65.56% weighted F1. Compared with the Inception configuration of Zhou et al. (2024), macro-F1 was 0.97 points lower and weighted F1 was 0.07 points higher. Under our local protocol, RepLKNet achieved similar aggregate scores (60.83% and 65.55%). Across the five alternative scores on the same TVTIF-MSBFN checkpoints, macro-F1 ranged from 56.46% to 60.67% and weighted F1 from 62.25% to 65.45%.

Overall accuracy on PTB-XL was 67.77%, yet the model rejected only 17.20% of the 536 HYP records on average. Excluding four overlapping waveforms changed macro-F1 from 60.77% to 60.73% and weighted F1 from 65.56% to 65.51%. HYP recall was unchanged.

# 5. Discussion

Changing the rejection score on the same networks made the trade-off between sensitivity and false rejection measurable. On deduplicated CPSC-U3, switching from MSP to OpenMax increased mean unknown recall by 8.83 percentage points with a 0.21-point increase in the rejection of known records. The threshold was calibrated on correctly classified known validation examples. That choice explains why a nominal upper tail of 5% in calibration does not imply a 5% rejection rate over all known test records.

The CPSC2018 results also illustrate why the choice of test population matters. Both our CPSC-U3 experiment and CPSC18-U3 in Zhou et al. (2024, Table 2) hold out PAC, LBBB and STE. These classes account for 13.52% of our historical test set (186/1,376), 14.33% of our deduplicated set (185/1,291) and 71.49% of their test set. Their Inception model scored 54.31% macro-F1 and 64.18% weighted F1 on that task. The proportion of unknown records affects class precision and the weights assigned to individual classes in weighted F1.

The error analysis suggests a concrete target for improvement. In the archived CPSC-U3 experiment, more than half of the LBBB examples were assigned to RBBB, whereas most missed STE records were assigned to normal rhythm. A single pooled rejection rate hides these different failure modes. On PTB-XL, a relatively high weighted F1 likewise coexisted with failure to reject more than four in five HYP records. Future evaluations should report errors by held-out diagnosis and compare rejection at matched levels of coverage for known classes.

## Limitations

Each protocol used one split. The architecture study used one seed, loss and placement comparisons used three, and PTB-XL used ten. Repeat patients or recordings may occur across the MIT-BIH, CinC2017 and CPSC2018 partitions. The observed variation across seeds describes training variability within each split.

Records linking models to predictions are incomplete for some historical backbone scores and 50 PTB-XL comparator runs. We therefore base our conclusions about individual components on the matched CPSC-U3 experiments.

# 6. Conclusion

With only known classes available for training and calibration, OpenMax detected 8.83 percentage points more unknown CPSC-U3 records than MSP on the same checkpoints. The known-class false rejection rate rose by 0.21 points. The gain from adding both regularizers to cross-entropy varied across seeds. On PTB-XL the model missed more than four in five hypertrophy records, highlighting the need to evaluate rejection separately for each held-out diagnosis.

## CRediT authorship contribution statement

**Dongchen Wu:** Writing – review & editing, Writing – original draft, Visualization, Validation, Software, Methodology, Investigation, Funding acquisition. **Xidong Wu:** Writing – review & editing, Validation, Software, Methodology. **Mingji Chen:** Writing – review & editing, Software, Methodology. **Chaoqun Yu:** Validation, Software. **Liping Xie:** Writing – review & editing, Writing – original draft, Validation, Supervision, Software, Project administration, Methodology, Investigation, Funding acquisition.

## Acknowledgments

This work was financially supported by the Natural Science Foundation of Liaoning Province of China (No. 2022-MS-118) and National Training Program of Innovation and Entrepreneurship for Undergraduates (No. 251395).

## Data and code availability

MIT-BIH, CinC2017, CPSC2018 and PTB-XL are available from their original repositories under the respective access terms. An earlier demonstration is available at https://github.com/Dongcheeeen/TVTIF-MSBFN-Open-Set-Recognition-of-ECG. It predates the controlled experiments reported here.

## Use of AI-assisted tools

OpenAI Codex assisted with language editing, code, experimental checks, figures and formatting. The built-in image generation tool assisted with the schematic illustrations in Figs. 1 and 2 on 16 and 17 September 2026.

# Appendix A. Corrected MIT-AL evaluation

The known classes are N, V and R. A and L are held out. Each seed uses the same 66,923 training, 8,403 validation and 9,219 test beats. The test set includes 881 unknown beats. We do not enforce patient separation. Section 4.4.3 gives the optimization and threshold calibration procedure.

**Table A.1.** Corrected MIT-AL comparison (%, mean ± sample SD over seeds 42–46). Bold and underlining mark the highest and second-highest means. Each method uses the same fixed partition.

| Method | Macro-F1 | Weighted F1 | Accuracy | Unknown recall |
| --- | --- | --- | --- | --- |
| EA (local adaptation) | 62.15 ± 2.75 | 84.30 ± 0.82 | 86.08 ± 0.56 | 4.90 ± 3.99 |
| CPL | **74.33 ± 2.94** | **90.30 ± 0.86** | **90.58 ± 0.84** | **51.01 ± 7.85** |
| OWCE | 73.83 ± 3.85 | 89.25 ± 0.87 | 89.92 ± 0.80 | 41.29 ± 7.98 |

**Table A.2.** Individual MIT-AL runs (%). Each checkpoint and its threshold were selected using known validation examples before testing. All five seeds enter Table A.1.

| Method | Seed | Macro-F1 | Weighted F1 | Accuracy | Unknown recall |
| --- | --- | --- | --- | --- | --- |
| EA (local adaptation) | 42 | 63.34 | 83.83 | 85.59 | 1.36 |
| EA (local adaptation) | 43 | 65.97 | 85.26 | 86.81 | 7.83 |
| EA (local adaptation) | 44 | 58.70 | 83.49 | 85.92 | 3.41 |
| EA (local adaptation) | 45 | 60.61 | 83.82 | 85.55 | 1.59 |
| EA (local adaptation) | 46 | 62.12 | 85.11 | 86.53 | 10.33 |
| CPL | 42 | 77.38 | 91.20 | 91.34 | 58.00 |
| CPL | 43 | 75.70 | 90.57 | 90.74 | 55.05 |
| CPL | 44 | 71.27 | 89.64 | 89.97 | 43.13 |
| CPL | 45 | 76.21 | 90.92 | 91.39 | 56.98 |
| CPL | 46 | 71.09 | 89.17 | 89.49 | 41.88 |
| OWCE | 42 | 74.60 | 88.27 | 88.75 | 29.17 |
| OWCE | 43 | 79.22 | 90.25 | 90.40 | 44.72 |
| OWCE | 44 | 68.42 | 88.40 | 89.42 | 38.14 |
| OWCE | 45 | 73.63 | 89.57 | 90.44 | 44.38 |
| OWCE | 46 | 73.24 | 89.77 | 90.60 | 50.06 |

EA denotes the local Entropy-Awareness adaptation. It omits the separate support adaptation and distance normalization of Wang et al. (2023). CPL denotes our convolutional prototype implementation. Sample SD uses a denominator of four.